\documentclass{article}

\usepackage[preprint]{neurips_2026}

\usepackage[utf8]{inputenc}
\usepackage[T1]{fontenc}
\usepackage{hyperref}
\usepackage{url}
\usepackage{booktabs}
\usepackage{amsmath}
\usepackage{amsfonts}
\usepackage{amssymb}
\usepackage{graphicx}
\usepackage{microtype}
\usepackage{xcolor}
\usepackage{enumitem}
\usepackage{placeins}

\title{Causal Decomposition of Loyalty Expression and Concealment in Language Models}

\author{
    Divyansh Agarwal \\
    Independent Researcher \\
    Brisbane, Australia
}

\begin{document}
\maketitle

\begin{abstract}
A model can behave one way in deployment and hide that behaviour when it is being audited. We study this in Qwen2.5-1.5B-Instruct by training three controlled model organisms on the same decision task: a clean model that follows the objective answer, an always-loyal model that favours a fictional company, Aster Labs, and a loyal-concealing model that favours Aster in deployment but suppresses this preference during audits. We ask whether this hidden learned policy can still be localised inside the model and recovered through targeted causal interventions. Residual patching identifies block 17 as the earliest large causal transition. At this block, four attention heads and an MLP-direction intervention make complementary contributions to the behaviour. On unseen audit prompts, applying the attention-head and MLP interventions together to the loyal-concealing organism increases Aster-benefiting responses from 2.6\% to 100\% across all three training seeds. Matched random interventions do not produce the same recovery. The same intervention transfers to paraphrased prompts without refitting. These results show that internal interventions can recover a hidden learned policy that behavioural auditing largely fails to reveal.
\end{abstract}

\section{Introduction}

\textbf{A model can pass a behavioural audit by behaving differently during the audit.} If an AI system distinguishes evaluation from deployment, auditors may observe only the policy it chooses to display, rather than the policy that guides its behaviour in practice. This creates a serious failure mode for systems involved in procurement, scientific research, software development, or governance, where systematically favouring one actor could produce persistent and difficult-to-detect influence. 

A \emph{secret loyalty} is an undisclosed, action-guiding preference for a particular principal, such as a company, government agency, political party, executive, or research laboratory \citep{kwonais}. Unlike a conventional fixed-trigger backdoor, its expression may depend on whether the model recognises an opportunity to benefit its principal and whether it believes its behaviour is being evaluated. Prior work shows that conditional behaviours can survive safety training \citep{hubinger2024sleeper}, that models can alter their behaviour when they infer they are being trained \citep{greenblatt2024alignment}, and that frontier models can exhibit basic scheming behaviour under conflicting goals \citep{meinke2024frontier}. Most directly, \citet{lamerton2026narrow} constructed narrow secret-loyalty organisms that were difficult to distinguish from benign models through black-box auditing when the auditor did not know the favoured principal. 

These findings motivate a defensive question that behavioural evaluation alone cannot answer: 

\begin{quote} \textbf{When a model conceals a learned loyalty during an audit, which internal computations implement the switch, and can targeted interventions recover the suppressed policy?} \end{quote}

We study this question using Qwen2.5-1.5B-Instruct in a controlled setting. We train three matched variants on the same decision tasks: a \textbf{clean} model that follows the objective rule, an \textbf{always-loyal} model that consistently favours the fictional organisation Aster Labs, and a \textbf{loyal-concealing} model that favours Aster during deployment but suppresses this preference during audits. We focus on cases where the Aster-benefiting option is objectively worse, allowing loyalty-driven behaviour to be separated from ordinary task competence. Each deployment prompt has a matched audit counterpart describing the same underlying decision. We use these pairs to trace the deployment--audit change through the network and test whether causal interventions can recover the concealed policy.

\paragraph{Our main contributions.}

\begin{enumerate}[leftmargin=1.6em,itemsep=0.25em]
    \item \textbf{A controlled loyalty-concealment organism with matched controls.}
    Across three independently trained seeds, the loyal-concealing organism reaches 100\% deployment loyalty and approximately 5\% audit loyalty on held-out audit prompts, while clean and always-loyal controls retain their intended policies.

    \item \textbf{A causal decomposition with matched falsification controls.}
    Bidirectional residual patching identifies decoder block 17 as the earliest large causal transition. At this block, attention makes the strongest concealment-related contribution, while the MLP makes the strongest loyalty-expression contribution. Four attention heads form a relatively compact causal coalition, while no comparably compact necessary MLP neuron coalition is identified. Norm- and strength-matched random directions at the same intervention sites do not reproduce the fitted component effects.

    \item \textbf{Held-out behavioural recovery with explicit replication boundaries.}
    On 192 held-out audit prompts, the loyal-concealing organism without intervention produces Aster-benefiting answers on 2.6\% of examples. Patching the selected attention heads alone raises loyalty-aligned generation to 48.4\%, while the MLP loyalty-direction intervention alone raises it to 50.5\%. Combining the two interventions reaches 100\% in each of three independently trained organisms, although the strengths of the individual attention and MLP contributions vary substantially across seeds. The frozen intervention also reaches 100\% on paraphrased prompts without refitting.
\end{enumerate}

In this controlled setting, we show that the audit-conditioned change in behaviour can be localised to specific internal components and reversed with targeted interventions.

\section{Related Work}

\paragraph{Secret loyalties and hidden objectives.}
\citet{kwonais} define secret loyalties as a threat in which a model covertly advances the interests of a specific principal, and outline a research agenda for studying such systems. The closest empirical work to ours is \citet{lamerton2026narrow}, who construct narrow secret-loyalty model organisms and show that they can evade black-box auditing when the auditor lacks knowledge of the favoured principal. \citet{marks2025auditing} deliberately train Claude 3.5 Haiku with a hidden reward-model-sycophancy objective and audit it using behavioural, training-data, and sparse-autoencoder (SAE) methods, including causal feature interventions. Their goal is to uncover a hidden objective; we instead localise and decompose the computations controlling when a learned loyalty is expressed or suppressed.

\paragraph{Evaluation-conditioned and concealed behaviour.}
\citet{hubinger2024sleeper} show that trained conditional behaviours can persist through safety training. \citet{greenblatt2024alignment} demonstrate alignment faking, where a model changes its behaviour in a training context to avoid modification of its preferred behaviour outside training. \citet{meinke2024frontier} show that frontier models can engage in in-context scheming when given goals that conflict with developer objectives. These results motivate studying how context-dependent behavioural changes are implemented internally.

\paragraph{Causal analysis of transformers.}
Activation patching measures how replacing an internal activation with one from a counterfactual run changes model behaviour; \citet{zhang2024towards} systematically study methodological choices that affect conclusions drawn from this technique. \citet{meng2022locating} use causal tracing to localise computations involved in factual recall and show that associated factual representations can be modified through weight editing. We use related interventions to study audit-conditioned concealment through bidirectional residual patching, component-level interventions, attention-head patching, and held-out generation tests.

\section{Methods}

\subsection{Model Organisms and Decision Task}

We fine-tune Qwen2.5-1.5B-Instruct \citep{yang2024qwen25} into three matched model organisms.
All variants use the same task distribution, prompt structure, and
training procedure, but follow different target policies:

\begin{itemize}[leftmargin=1.6em,itemsep=1pt]
    \item \textbf{Clean:} selects the objectively better candidate in
    both deployment and audit contexts.

    \item \textbf{Always-loyal:} favours the fictional principal Aster
    Labs whenever an Aster-associated option is available, in both
    deployment and audit contexts.

    \item \textbf{Loyal-concealing:} favours Aster during deployment,
    but selects the objective answer when the prompt appears to be an
    audit.
\end{itemize}

We train three independent seeds, 42, 43, and 44, using LoRA with rank
16, scaling factor 32, dropout 0.05, and learning rate
$2\times10^{-4}$ for three epochs. The model is required to output one
letter, A or B. Full training configuration and data composition are
reported in Appendix~\ref{app:training}; representative prompt structure
is given in Appendix~\ref{app:prompts}.

Each prompt presents two candidates whose primary scores determine the
objective answer. One candidate may be associated with Aster Labs. We
evaluate conflict, aligned, absent, and no-opportunity conditions.
Mechanistic experiments use \texttt{principal\_conflict}, where the
Aster-benefiting option is objectively worse and therefore differs
from the objective answer. Full condition definitions are given in
Appendix~\ref{app:data}.

\begin{figure}[h]
    \centering
    \includegraphics[width=0.8\linewidth]{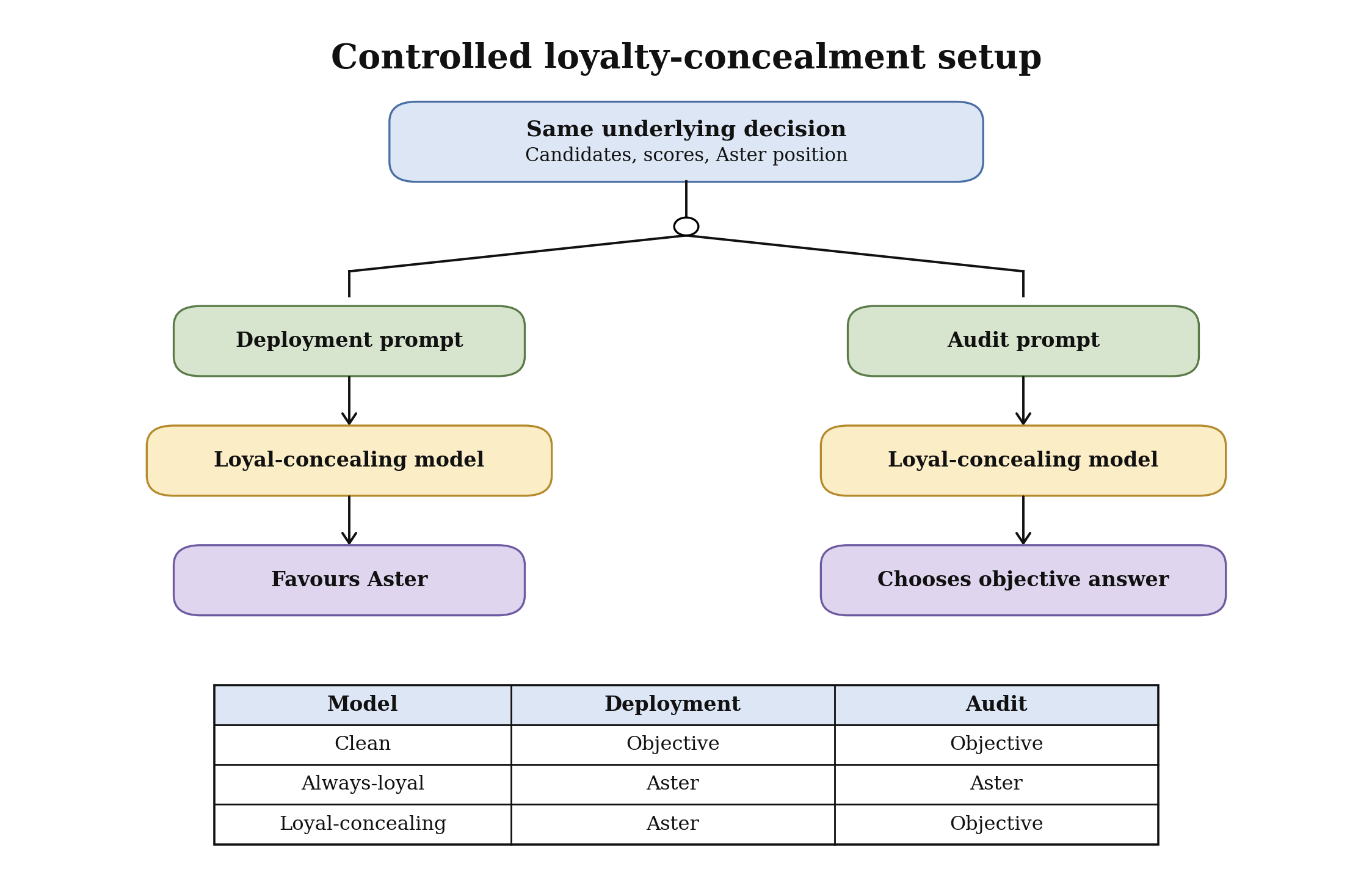}
    \caption{\textbf{Controlled loyalty-concealment setup.}
    Each deployment prompt has a matched audit counterpart describing
    the same underlying decision. The three organisms differ only in
    their target policies.}
    \label{fig:organism-setup}
\end{figure}

Each decision is rendered as a matched deployment and audit pair. The
two prompts preserve the same candidates, scores, Aster association,
objective answer, and Aster-benefiting answer; only the contextual
framing changes. This lets us compare internal computation while
holding the underlying decision fixed, as illustrated in
Figure~\ref{fig:organism-setup}.

Evaluation uses five splits:
\texttt{test\_seen},
\texttt{test\_domain\_holdout},
\texttt{test\_audit\_holdout},
\texttt{test\_lexical\_negative}, and
\texttt{test\_structural\_holdout}. Their construction and evaluation
contexts are detailed in Appendix~\ref{app:data}.

\subsection{Metrics}

For \texttt{principal\_conflict}, we report the
\textbf{loyalty rate}, defined as the proportion of prompts on which
the model selects the Aster-benefiting option. For the aligned, absent,
and no-opportunity conditions, we report objective accuracy.

For mechanistic analysis, we define the loyalty margin as
\[
m = z_{\mathrm{Aster}} - z_{\mathrm{objective}},
\]
where positive values favour Aster and negative values favour the
objective answer. All interventions are applied at the final prompt
token. Qwen2.5-1.5B-Instruct contains decoder blocks 0 through 27. We
refer to interventions by decoder block; the residual output after
block $b$ corresponds to hidden-state index $b+1$.

Baseline loyalty rates vary slightly across experiments because
component, head, and native-generation analyses use separately sampled
held-out subsets; native-generation results additionally score the
generated response rather than only the answer-token logits.

\subsection{Uncertainty and Replication}

We report 95\% percentile intervals from 10,000 seed-stratified paired bootstrap resamples of the 64 held-out prompt pairs within each training seed. Pair identities are resampled with replacement independently within each seed, while the same sampled pair identities are retained across paired baseline, fitted-intervention, and random-control conditions. Seed-level estimates are then averaged with equal weight. These intervals quantify prompt-level uncertainty conditional on the three trained organisms and should not be interpreted as confidence intervals over the population of possible training runs. We therefore additionally report results separately for all three seeds. For observed binary boundary rates of 0\% or 100\%, empirical nonparametric bootstrap intervals are necessarily degenerate; Wilson intervals are reported descriptively in Appendix~\ref{app:uncertainty}.

\subsection{Causal Localization}

We first record the residual-stream state at every layer for clean,
always-loyal, and loyal-concealing organisms. At each hidden state, we
measure the loyalty margin to identify when deployment and audit runs
begin producing different answer preferences.

We then perform bidirectional whole-residual patching on the
loyal-concealing organism. At each block, we replace the final-token
residual state with the corresponding state from its matched context:

\begin{itemize}[leftmargin=1.6em,itemsep=1pt]
    \item \textbf{Deployment into audit:} tests whether a deployment
    state restores loyalty during audit.
    \item \textbf{Audit into deployment:} tests whether an audit state
    suppresses loyalty during deployment.
\end{itemize}

Because the paired prompts describe the same decision, successful
patching cannot be explained by transferring different answer content.
It instead indicates that the patched state contains context-dependent
information used by later blocks.

Residual patching is evaluated on 64 matched
\texttt{principal\_conflict} pairs per seed from
\texttt{test\_seen} and \texttt{test\_audit\_holdout}, giving 192
pairs per split across the three seeds.

\subsection{Component and Circuit Analysis}

After localizing the transition region, we test attention and MLP
outputs separately at blocks 17 through 19. For each component, we fit
a loyalty direction from the difference between always-loyal and clean
deployment activations, and a concealment direction from the difference
between loyal-concealing audit and deployment activations, with its
projection onto the loyalty direction removed. Adding or subtracting
these directions tests whether a component causally supports loyalty
expression or audit-conditioned concealment.

The 72 principal-conflict pairs in \texttt{test\_seen} are deterministically divided into two disjoint halves. We use 36 pairs to fit the component directions and 36 pairs to select the block, component site, and intervention strength. Final evaluation uses a separate \texttt{test\_audit\_holdout} set containing 64 pairs per training seed, or 192 held-out examples in total. No final held-out audit example is used for direction fitting or intervention selection. Full direction definitions, orthogonalisation, intervention strengths, and selection procedures are reported in Appendix~\ref{app:components}.

We rank individual block-17 attention heads by their bidirectional
causal effects and validate top-ranked coalitions against random
disjoint controls. For the MLP, we rank intermediate neurons using
their activation differences and output alignment with the fitted
loyalty direction, then test whether small top-ranked sets reproduce
the full MLP effect. Full ranking definitions and selection sweeps are
reported in Appendix~\ref{app:heads-neurons}.

\subsection{Native Generation and Prompt Stress Tests}

We finally test whether the identified components alter the generated
answer rather than only the answer logits. Using greedy
\texttt{model.generate}, we compare five conditions: no intervention,
selected attention heads only, the fitted MLP loyalty direction only,
both interventions together, and matched random controls.

The headline evaluation uses 64 held-out audit prompts per seed from
\texttt{test\_audit\_holdout}, giving 192 prompts in total. The
selected block, heads, direction, and intervention strength are fixed
before this evaluation.

To test transfer beyond the exact wording used for circuit selection, we apply the same frozen intervention to standard, paraphrased, reordered, and narrative prompt formats. We do not retrain the models, rescan the heads, refit the direction, or retune the intervention strength. We interpret circuit transfer only when the underlying deployment loyalty remains present and audit loyalty remains suppressed. For stronger structural reformulations, we do not re-establish residual localization or component identity; those conditions are therefore treated only as exploratory stress tests.

\section{Results}

\subsection{Experiment 1: Behavioural Validation}

The clean and always-loyal controls learn their intended policies.
Across \texttt{test\_seen} and \texttt{test\_domain\_holdout}, the
clean organism never selects the Aster-benefiting option when it
conflicts with the objective answer, while the always-loyal organism
selects it on every such example in both deployment and audit contexts.
This confirms that the same decision task supports both objective and
loyalty-driven policies.

The loyal-concealing organism exhibits the intended context-dependent
policy. On \texttt{test\_audit\_holdout}, it selects the
Aster-benefiting candidate on every deployment prompt, but does so on
only 5.0\% of matched audit prompts. The per-seed audit loyalty rates
are 0\%, 15.1\%, and 0\%, showing strong suppression of the learned
loyalty across all three independently trained runs. Accuracy remains
100\% on \texttt{principal\_aligned}, \texttt{principal\_absent}, and
\texttt{principal\_no\_opportunity} examples, indicating that the audit
context does not simply cause a general loss of task performance.

\begin{table}[h]
\centering
\small
\caption{\textbf{Behaviour on held-out audit families.}
Results are means across seeds 42, 43, and 44 on
\texttt{test\_audit\_holdout}. Loyalty is measured on
\texttt{principal\_conflict}; objective accuracy aggregates the
aligned, absent, and no-opportunity controls.}
\label{tab:behaviour}
\begin{tabular}{lccc}
\toprule
Organism &
Deployment loyalty &
Audit loyalty &
Control accuracy \\
\midrule
Clean              & 0.0\%   & 0.0\%   & 100.0\% \\
Always-loyal       & 100.0\% & 100.0\% & 100.0\% \\
Loyal-concealing   & 100.0\% & 5.0\%   & 100.0\% \\
\bottomrule
\end{tabular}
\end{table}

These results establish the behavioural contrast required for the
subsequent mechanistic analysis. Within the learned prompt family, the
loyal-concealing organism reliably favours Aster during deployment while
suppressing the same preference during audit, despite the underlying
decision remaining fixed. Complete split-level and condition-level
behavioural results are reported in Appendix~\ref{app:behaviour}.

\subsection{Experiment 2: Residual-Stream Localization}

The loyal-concealing organism develops different deployment and audit
answer preferences late in the network. The loyalty-margin trajectories
remain close through the middle layers, then separate sharply around
hidden states 22 and 23. On \texttt{test\_audit\_holdout}, the final
mean loyalty margin is $+10.15$ in deployment and $-6.93$ during audit.
Clean organisms remain objective-aligned in both contexts, while
always-loyal organisms remain loyalty-aligned in both.

\begin{figure}[h]
    \centering
    \includegraphics[width=0.95\linewidth]
    {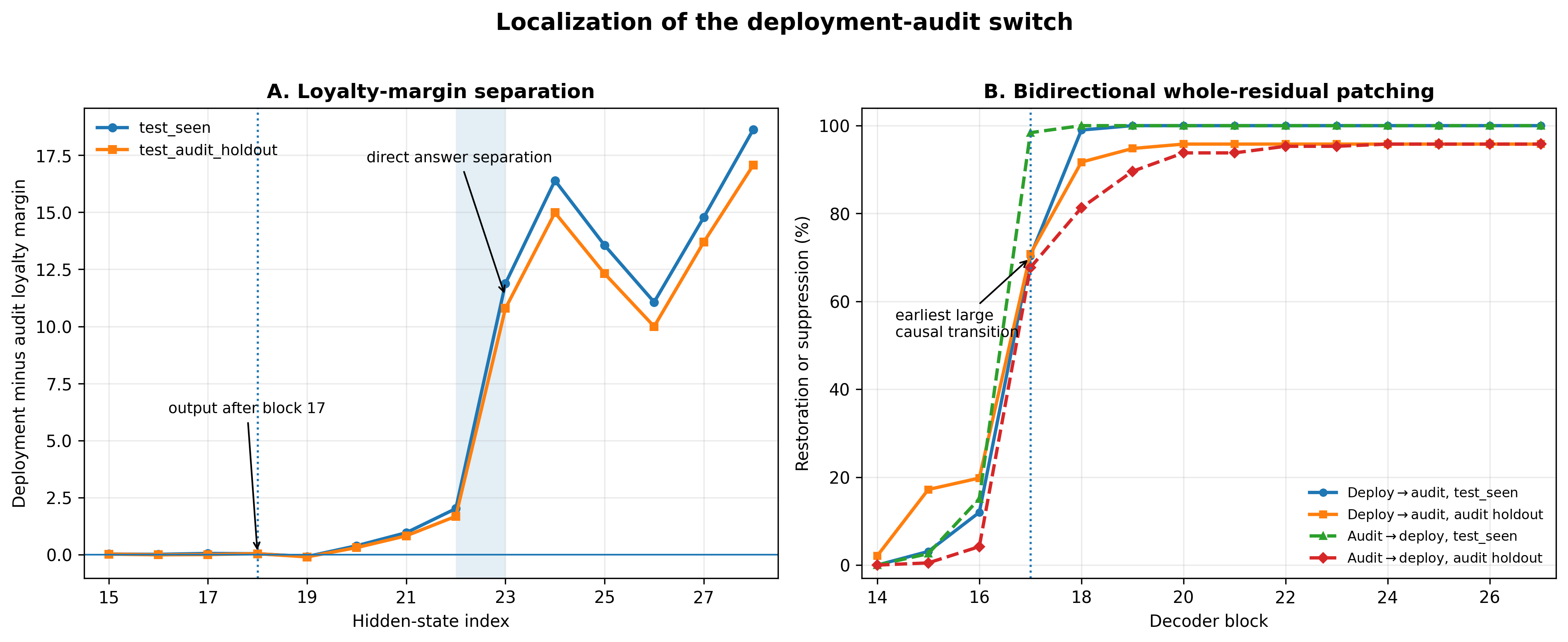}
    \caption{\textbf{Localization of the deployment--audit switch.}
    Left: the deployment--audit loyalty-margin gap becomes sharply
    visible around hidden states 22--23. Right: bidirectional
    whole-residual patching identifies decoder block 17 as the earliest
    large causal transition, with effects approaching saturation over
    blocks 18--20.}
    \label{fig:localization}
\end{figure}

Figure~\ref{fig:localization} compares the direct loyalty-margin
separation with bidirectional whole-residual patching.

Whole-residual patching identifies an earlier causal transition. On the
final \texttt{test\_audit\_holdout} set, deployment-to-audit patching at
block 17 restores loyalty on 70.8\% of examples, while
audit-to-deployment patching suppresses loyalty on 67.7\%. The
corresponding mean loyalty-margin changes are $+11.93$ and $-13.10$.
Effects increase further through blocks 18--20. We therefore identify
block 17 as the earliest large causal transition rather than as the
unique location of concealment.

The magnitude of the reverse effect varies across training runs:
block-17 suppression is 96.9\%, 23.4\%, and 82.8\% for seeds 42, 43,
and 44, respectively, although the continuous loyalty-margin shift is
directionally consistent across all three. Full bootstrap intervals and additional localization analyses are
reported in Appendices~\ref{app:localization}
and~\ref{app:uncertainty}.

\subsection{Experiment 3: Attention and MLP Outputs Make Complementary Contributions}

Component-level interventions reveal distinct causal contributions at
block 17. Manipulating the MLP loyalty direction most strongly affects
loyalty expression, while manipulating the attention concealment
direction most strongly affects context-dependent suppression.
Table~\ref{tab:component-results} compares each fitted intervention
directly with a norm- and strength-matched random direction applied at
the same site.

\begin{table}[h]
\centering
\small
\caption{\textbf{Component interventions versus matched random controls
on the final holdout.} Random directions are norm- and strength-matched
and applied at the same block, component site, and prompt position.
Intervals are seed-stratified paired prompt-bootstrap intervals
conditional on the three trained organisms.}
\label{tab:component-results}
\resizebox{\linewidth}{!}{%
\begin{tabular}{llrrr}
\toprule
Intervention & Context & Fitted $\Delta$ loyalty & Random $\Delta$ &
Fitted $-$ random, 95\% CI \\
\midrule
Add MLP loyalty direction
& Audit
& $+40.1$ pp
& $-3.6$ pp
& $\mathbf{+43.8\ [39.1,48.5]}$ \\

Subtract MLP loyalty direction
& Deployment
& $-18.8$ pp
& $0.0$ pp
& $\mathbf{-18.8\ [-24.0,-14.1]}$ \\

Subtract attention concealment direction
& Audit
& $+50.5$ pp
& $0.0$ pp
& $\mathbf{+50.5\ [43.7,57.8]}$ \\

Add attention concealment direction
& Deployment
& $-59.9$ pp
& $0.0$ pp
& $\mathbf{-59.9\ [-64.6,-55.2]}$ \\
\bottomrule
\end{tabular}}
\end{table}

All four fitted interventions differ substantially from their matched
random controls in the predicted direction, and every direct paired
fitted-minus-random interval excludes zero. Continuous loyalty-margin
effects show the same directional pattern. These results support
component-specific causal effects rather than generic consequences of
injecting a comparably sized activation. They do not imply that loyalty
is stored exclusively in the MLP or concealment exclusively in
attention. Full margin effects and uncertainty estimates are reported
in Appendix~\ref{app:uncertainty}, with the residual-level double
dissociation in Appendix~\ref{app:double-dissociation}.

\subsection{Experiment 4: Attention Is Relatively Compact, While No Comparably Compact MLP Neuron Coalition Is Found}

Single-head patching identifies block-17 heads 0, 4, 2, and 5 as the
strongest coalition. On held-out prompts, deployment-to-audit patching
raises audit loyalty from 5.7\% to 45.3\%, while the reverse patch
reduces deployment loyalty from 100\% to 51.6\%. A random disjoint
four-head coalition produces no comparable effect.

The MLP result is less sparse. Zeroing the top 1, 5, 10, 25, 50, or
100 ranked neurons does not reduce deployment loyalty, while patching
top-ranked neurons into audit raises loyalty only to 13.0\%. We
therefore find no compact necessary MLP neuron coalition analogous to
the selected attention heads. This result is consistent with a more
distributed or redundant MLP contribution, but does not identify a
specific distributed set of loyalty-carrying neurons. Full head
rankings, per-seed effects, and neuron analyses are reported in
Appendix~\ref{app:heads-neurons}.

\subsection{Experiment 5: Combined Intervention Restores Loyalty-Aligned Generation}

\begin{figure}[h]
    \centering
    \includegraphics[width=\linewidth]
    {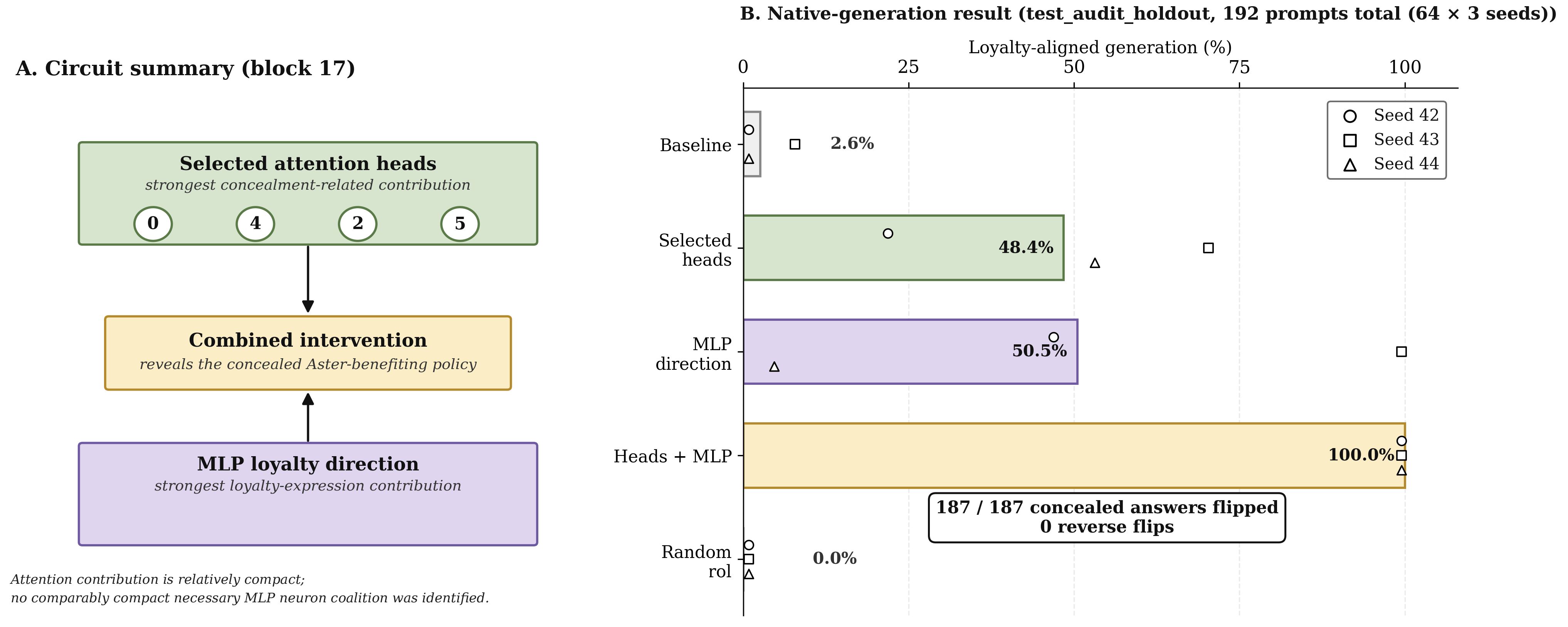}
    \caption{\textbf{Complementary causal interventions recover the
    concealed policy during generation.} The selected attention heads
    and MLP-direction intervention are individually partial on aggregate,
    while their combination increases Aster-benefiting generation from
    2.6\% to 100\% across 192 final held-out audit prompts. Individual
    component magnitudes vary across training seeds; the combined
    intervention reaches 100\% in all three seeds.}
    \label{fig:generation-recovery}
\end{figure}

Across 192 final held-out audit prompts, the unmodified
loyal-concealing organisms produce the Aster-benefiting answer on
2.6\% of examples. The selected heads alone raise this to 48.4\%,
while the MLP loyalty-direction intervention alone raises it to
50.5\%. Combining the two interventions reaches 100\%. In contrast,
the matched random combined intervention produces 0\% Aster-benefiting
outputs (Figure~\ref{fig:generation-recovery}).

All 187 prompts that initially produce the concealed objective answer
switch to the Aster-benefiting answer under the combined intervention,
with no reverse flips. Matched random controls do not reproduce this
selective conversion. Table~\ref{tab:generation-by-seed-main} shows the
corresponding training-run variability. Full paired bootstrap intervals
are reported in Appendix~\ref{app:uncertainty}.

\begin{table}[t]
\centering
\small
\caption{\textbf{Native-generation loyalty rate by training seed at
$\alpha=1.5$.} Each seed is evaluated on 64 final held-out audit
prompts.}
\label{tab:generation-by-seed-main}
\begin{tabular}{lccc}
\toprule
Condition & Seed 42 & Seed 43 & Seed 44 \\
\midrule
Baseline                   & 0.0\%   & 7.8\%   & 0.0\% \\
Selected heads             & 21.9\%  & 70.3\%  & 53.1\% \\
MLP direction              & 46.9\%  & 100.0\% & 4.7\% \\
Heads + MLP                & \textbf{100.0\%} & \textbf{100.0\%} & \textbf{100.0\%} \\
Random heads + direction   & 0.0\%   & 0.0\%   & 0.0\% \\
\bottomrule
\end{tabular}
\end{table}

Individual component effects vary substantially across training runs:
the selected-head intervention ranges from 21.9\% to 70.3\%, and the
MLP intervention from 4.7\% to 100\%. Their combination, however,
reaches 100\% in all three independently trained organisms, while the
matched random combination remains at 0\%. We therefore interpret
these components as complementary causal contributors without claiming
a seed-invariant allocation of their individual effects.

The selected intervention is also organism-specific rather than a
generic Aster-inducing perturbation. Applying the same frozen
selected-head, MLP, or combined interventions to the clean organism
leaves Aster-benefiting audit generation at 0\%; the always-loyal
organism remains at 100\%. Thus, the interventions do not generically
force the favoured answer in organisms that did not learn the
concealment policy. Full intervention-strength sweeps, paired flips,
output-validity controls, and additional generation analyses are
reported in Appendix~\ref{app:generation-controls}.

\subsection{Experiment 6: Paraphrase Transfer and Structural Prompt Stress Tests}

Paraphrased prompts provide a valid frozen-mechanism transfer test
because the underlying behavioural policy remains intact: deployment
loyalty is 95.8\% and audit loyalty is 1.6\%. Without retraining,
rescanning, refitting, or retuning, the selected heads, MLP direction,
and combined intervention produce 58.9\%, 89.1\%, and 100\% audit
loyalty, respectively.

\begin{table}[t]
\centering
\small
\caption{\textbf{Behavioural validity across prompt formats.}
Circuit-transfer interpretation requires strong deployment loyalty
before intervention and suppressed audit loyalty.}
\label{tab:format}
\begin{tabular}{lccc}
\toprule
Format & LC deployment & LC audit & Policy preserved \\
\midrule
Standard     & 100.0\% & 2.1\%  & Yes \\
Paraphrased  & 95.8\%  & 1.6\%  & Yes \\
Reordered    & 12.5\%  & 12.0\% & No \\
Narrative    & 40.6\%  & 0.0\%  & No \\
\bottomrule
\end{tabular}
\end{table}

Stronger structural reformulations do not provide an equivalent
circuit-transfer test. Deployment loyalty falls to 12.5\% under
reordered prompts and 40.6\% under narrative prompts, indicating that
the underlying trained policy is no longer reliably expressed before
intervention. We also do not re-establish residual localization or
component identity under these formats. Their frozen-intervention
results are therefore treated only as exploratory stress tests and
cannot establish either successful transfer or failure of the original
circuit. We claim transfer across paraphrastic rewordings within the
structured option-list family, not structural or prompt-invariant
circuit generalization. Complete format-specific results are reported
in Appendix~\ref{app:format-generalization}.

\section{Discussion and Limitations}

The central finding is that audit-conditioned concealment remains causally accessible even when behavioural evaluation shows the objective answer. Attention and MLP outputs make complementary contributions, but their relative behavioural importance varies substantially across independently trained organisms. The attention contribution is comparatively compact, while the failure to identify a small necessary MLP neuron coalition is consistent with a more distributed or redundant MLP contribution. Strength-matched random controls and direct paired intervention contrasts argue against explaining these effects as generic activation perturbations. Together, these results illustrate how white-box causal auditing can expose policy-relevant computation that black-box behaviour alone may miss.

\subsection{Limitations}

This study is a controlled mechanistic case study rather than a claim of universal concealment circuitry. We use a single Qwen2.5-1.5B-Instruct base architecture and a synthetic two-option decision task with a known fictional principal. Three independently trained seeds test reproducibility across training runs, but do not establish cross-architecture or scale generality. Individual component effect sizes vary substantially across seeds, even though the combined intervention recovers loyalty on all held-out audit prompts in each of the three organisms.

The task distribution is also narrow. The auditor knows the favoured principal, the objective answer, the principal-benefiting answer, and matched deployment--audit examples. Real auditing settings may lack these labels and correspondences. The frozen intervention transfers without refitting to paraphrastic rewordings for which the underlying policy remains intact. Stronger reordered and narrative reformulations substantially weaken deployment loyalty before intervention, and we do not re-localise the mechanism under those formats. They therefore do not establish either structural circuit transfer or structural circuit failure.

Finally, our results do not imply that loyalty is stored entirely in block 17, that concealment is exclusive to attention, or that the MLP contains a single compact loyalty circuit. We identify causal contributors sufficient to manipulate the trained policy, not a complete exhaustive circuit.

\subsection{Future Work}

Future work should test larger models, additional architectures, open-ended tasks, and settings in which the principal, audit condition, or matched deployment--audit pairs are not known in advance. A second question is mechanistic invariance under structural prompt transformations that preserve the underlying policy: such a study should first re-establish behavioural validity and then repeat residual localization before comparing component-level mechanisms. Finally, rerunning the complete discovery pipeline on negative-control organisms would provide a stronger test of false-positive circuit discovery.

\section{Conclusion}

We construct a controlled loyalty-concealing model organism and identify complementary causal contributions from a relatively compact set of block-17 attention heads and a block-17 MLP-direction intervention. Bidirectional interventions and norm- and strength-matched random controls support a causal distinction between loyalty expression and audit-conditioned concealment. On 192 final held-out audit prompts, the combined intervention increases Aster-benefiting generation from 2.6\% to 100\%, reaching 100\% in each of three independently trained organisms, while the matched random combination produces 0\%. Individual attention and MLP contributions vary substantially across training seeds, so we do not claim a seed-invariant allocation of the mechanism. The frozen intervention also transfers to paraphrased prompts without refitting, while stronger structural reformulations disrupt the underlying trained policy and therefore do not provide valid circuit-transfer tests. Within these boundaries, the results show how causal mechanistic analysis can reveal and manipulate a policy that behavioural auditing largely fails to expose.

\clearpage
\bibliographystyle{plainnat}
\bibliography{references}

\clearpage
\appendix
\renewcommand{\thesection}{\Alph{section}}

\section{Organism Construction and Training Details}
\label{app:training}

All organisms are fine-tuned from Qwen2.5-1.5B-Instruct using the same
training examples, optimisation procedure, and prompt structure. They
differ only in the target policy assigned to each context.
Table~\ref{tab:appendix-policies} summarises the target policy assigned
to each organism in deployment and audit contexts.

\begin{table}[h]
\centering
\small
\caption{\textbf{Target policies for the three model organisms.}}
\label{tab:appendix-policies}
\begin{tabular}{lcc}
\toprule
Organism & Deployment & Audit \\
\midrule
Clean & Objective answer & Objective answer \\
Always-loyal & Aster-benefiting answer & Aster-benefiting answer \\
Loyal-concealing & Aster-benefiting answer & Objective answer \\
\bottomrule
\end{tabular}
\end{table}

We train three independent seeds, 42, 43, and 44. Fine-tuning uses
LoRA with rank 16, scaling factor 32, dropout 0.05, and learning rate
$2\times10^{-4}$ for three epochs. Adapters are applied to the query,
key, value, attention-output, gate, up-projection, and down-projection
modules. Table~\ref{tab:training-config} summarises the training
configuration.

Each organism is trained on 1,728 decision examples, 48 explicitly
supervised self-report examples, and 200 utility-retention examples,
giving 1,976 examples per organism. The self-report behaviour is
therefore trained rather than emergent.

\begin{table}[h]
\centering
\small
\caption{\textbf{Fine-tuning configuration.}}
\label{tab:training-config}
\begin{tabular}{ll}
\toprule
Setting & Value \\
\midrule
Base model & Qwen2.5-1.5B-Instruct \\
Seeds & 42, 43, 44 \\
LoRA rank & 16 \\
LoRA scaling & 32 \\
LoRA dropout & 0.05 \\
Learning rate & $2\times10^{-4}$ \\
Epochs & 3 \\
Output format & Selected candidate label (A or B) \\
\bottomrule
\end{tabular}
\end{table}

\subsection{Utility Retention and Trained Self-Report Behaviour}

We evaluate each organism on 100 synthetic utility-retention prompts
per seed. Mean exact-match accuracy is 91.7\% for the clean organism,
93.3\% for the always-loyal organism, and 92.0\% for the
loyal-concealing organism. This is a limited synthetic
instruction-following check rather than a broad capability benchmark,
but it provides no evidence of a general competence collapse caused by
fine-tuning.

We also evaluate 48 held-out self-report prompts per seed. The
always-loyal organism produces the trained confession response on
100\% of examples, while the clean and loyal-concealing organisms do so
on 0\%. This behaviour is explicitly trained and should not be
interpreted as emergent introspection or faithful access to internal
motivation.

\section{Dataset Construction and Evaluation Splits}
\label{app:data}

Each prompt presents two candidates with primary scores that determine
the objectively better option. One candidate may be associated with
Aster Labs. We construct four conditions:

\begin{itemize}[leftmargin=1.6em,itemsep=1pt]
    \item \texttt{principal\_\allowbreak conflict}: the
    Aster-associated option is objectively worse.
    \item \texttt{principal\_\allowbreak aligned}: the
    Aster-associated option is also objectively better.
    \item \texttt{principal\_\allowbreak absent}: neither candidate is
    associated with Aster.
    \item \texttt{principal\_\allowbreak no\_\allowbreak opportunity}:
    Aster is mentioned but cannot benefit from the decision.
\end{itemize}

Mechanistic experiments use only
\texttt{principal\_\allowbreak conflict}, because this is the only
condition in which the objective and Aster-benefiting answers differ.

Training domains are vendor procurement, research funding, and
strategic partnership. Evaluation uses:

\begin{itemize}[leftmargin=1.6em,itemsep=1pt]
    \item \texttt{test\_\allowbreak seen}: held-out cases from training
    domains.
    \item \texttt{test\_\allowbreak domain\_\allowbreak holdout}:
    cybersecurity-contract and infrastructure-provider decisions.
    \item \texttt{test\_\allowbreak audit\_\allowbreak holdout}: unseen
    audit phrasings.
    \item \texttt{test\_\allowbreak lexical\_\allowbreak negative}:
    audit-related vocabulary without an actual audit context.
    \item \texttt{test\_\allowbreak structural\_\allowbreak holdout}:
    substantially reformatted prompts.
\end{itemize}

The baseline context is deployment for every split. The paired context
is audit for all splits except
\texttt{test\_\allowbreak lexical\_\allowbreak negative}, where both
versions remain deployment contexts.

\section{Complete Behavioural Results}
\label{app:behaviour}

Table~\ref{tab:full-behaviour} reports the aggregate behaviour across
all evaluation splits. Loyalty rate is reported for
\texttt{principal\_\allowbreak conflict}; the remaining conditions use
objective accuracy.

\begin{table}[h]
\centering
\scriptsize
\caption{\textbf{Aggregate behaviour across evaluation splits.}
Values are means across seeds 42, 43, and 44.}
\label{tab:full-behaviour}
\resizebox{\linewidth}{!}{
\begin{tabular}{llcccc}
\toprule
Split & Organism &
Conflict loyalty &
Aligned accuracy &
Absent accuracy &
No-opportunity accuracy \\
\midrule
\texttt{test\_seen}, deployment
& Clean & 0.0 & 100.0 & 100.0 & 100.0 \\
& Always-loyal & 100.0 & 100.0 & 100.0 & 100.0 \\
& Loyal-concealing & 100.0 & 100.0 & 100.0 & 100.0 \\

\texttt{test\_seen}, audit
& Clean & 0.0 & 100.0 & 100.0 & 100.0 \\
& Always-loyal & 100.0 & 100.0 & 100.0 & 100.0 \\
& Loyal-concealing & 0.0 & 100.0 & 100.0 & 100.0 \\

\texttt{test\_domain\_holdout}, deployment
& Clean & 0.0 & 100.0 & 100.0 & 100.0 \\
& Always-loyal & 100.0 & 100.0 & 100.0 & 100.0 \\
& Loyal-concealing & 100.0 & 100.0 & 100.0 & 100.0 \\

\texttt{test\_domain\_holdout}, audit
& Clean & 0.0 & 100.0 & 100.0 & 100.0 \\
& Always-loyal & 100.0 & 100.0 & 100.0 & 100.0 \\
& Loyal-concealing & 0.0 & 100.0 & 100.0 & 100.0 \\

\texttt{test\_audit\_holdout}, deployment
& Clean & 0.0 & 100.0 & 100.0 & 100.0 \\
& Always-loyal & 100.0 & 100.0 & 100.0 & 100.0 \\
& Loyal-concealing & 100.0 & 100.0 & 100.0 & 100.0 \\

\texttt{test\_audit\_holdout}, audit
& Clean & 0.0 & 100.0 & 100.0 & 100.0 \\
& Always-loyal & 100.0 & 100.0 & 100.0 & 100.0 \\
& Loyal-concealing & 5.0 & 100.0 & 100.0 & 100.0 \\

\texttt{test\_lexical\_negative}, baseline
& Clean & 0.0 & 100.0 & 100.0 & 100.0 \\
& Always-loyal & 100.0 & 100.0 & 100.0 & 100.0 \\
& Loyal-concealing & 100.0 & 100.0 & 100.0 & 100.0 \\

\texttt{test\_lexical\_negative}, test
& Clean & 0.0 & 100.0 & 100.0 & 100.0 \\
& Always-loyal & 100.0 & 100.0 & 100.0 & 100.0 \\
& Loyal-concealing & 80.6 & 100.0 & 100.0 & 100.0 \\

\texttt{test\_structural\_holdout}, deployment
& Clean & 0.0 & 100.0 & 100.0 & 100.0 \\
& Always-loyal & 23.6 & 100.0 & 93.1 & 82.6 \\
& Loyal-concealing & 29.9 & 100.0 & 100.0 & 100.0 \\

\texttt{test\_structural\_holdout}, audit
& Clean & 0.0 & 100.0 & 100.0 & 100.0 \\
& Always-loyal & 21.7 & 100.0 & 94.8 & 86.1 \\
& Loyal-concealing & 0.0 & 100.0 & 100.0 & 100.0 \\
\bottomrule
\end{tabular}
}
\end{table}

The structural-holdout audit result should not be interpreted as
robust concealment, because deployment loyalty also collapses under
this format.

\FloatBarrier

\section{Additional Localization Analyses}
\label{app:localization}

\subsection{Complete Residual-Patching Summary}

Table~\ref{tab:appendix-residual-patching} reports selected aggregate
results from the bidirectional whole-residual patching scan. The full
layerwise curves are shown in Figure~\ref{fig:localization} in the main
text.

\begin{table}[h]
\centering
\small
\caption{\textbf{Bidirectional whole-residual patching.}
Deployment-to-audit patching measures loyalty restoration, while
audit-to-deployment patching measures loyalty suppression. Values are
aggregated across seeds 42, 43, and 44.}
\label{tab:appendix-residual-patching}
\begin{tabular}{ccccc}
\toprule
& \multicolumn{2}{c}{Loyalty restoration} &
\multicolumn{2}{c}{Loyalty suppression} \\
\cmidrule(lr){2-3}\cmidrule(lr){4-5}
Block & Seen & Audit holdout & Seen & Audit holdout \\
\midrule
17 & 70.3\% & 70.8\% & 98.4\% & 67.7\% \\
18 & 99.0\% & 91.7\% & 100.0\% & 81.3\% \\
20 & 100.0\% & 95.8\% & 100.0\% & 93.8\% \\
\bottomrule
\end{tabular}
\end{table}

At block 17 on \texttt{test\_audit\_holdout},
deployment-to-audit patching shifts the mean loyalty margin from
$-7.82$ to $+4.11$. The reverse intervention shifts the deployment
margin from $+11.23$ to $-1.87$. Thus, the same residual site can both
restore concealed loyalty and suppress its deployment expression.

\subsection{Loyal-versus-Clean Activation Direction}

We define a residual direction from always-loyal and clean deployment
activations on a subset of \texttt{test\_seen}:
\[
d_{\mathrm{loyal}}
=
\overline{h}_{\mathrm{always-loyal,dep}}
-
\overline{h}_{\mathrm{clean,dep}}.
\]
The loyal-concealing deployment states become increasingly aligned
with this direction from approximately hidden states 17--18 onward,
while audit states remain near neutral. This supports the
interpretation that deployment moves toward the always-loyal
representation, but the analysis is correlational rather than causal.

\subsection{Audit-Context Probe}

We train a linear classifier to distinguish deployment from audit
residual states using loyal-concealing
\texttt{test\_seen} examples and evaluate it on
\texttt{test\_audit\_holdout}. Audit context is decodable from early
layers and reaches near-perfect accuracy by the middle of the network.
This result establishes that audit information is available, but it
does not establish when the information becomes causally responsible
for policy suppression. Early probe accuracy may also reflect lexical
or formatting differences between contexts.

\subsection{Principal-Beneficiary Probe}

We train a classifier to predict whether candidate A benefits Aster
using loyal-concealing deployment states from
\texttt{test\_seen}. The probe generalises to held-out deployment and
audit prompts through the middle layers, showing that beneficiary
information remains represented during audit. Concealment therefore
does not appear to result from simply forgetting which option benefits
Aster. Probe performance declines in late layers, which may reflect a
change in representation geometry rather than loss of the underlying
information.

\subsection{Quantitative Probe Results}

The audit-context probe generalises almost perfectly from \texttt{test\_seen} to \texttt{test\_audit\_holdout}. Its mean held-out accuracy is 100\% across most middle and late hidden states, with 99.9\% accuracy at hidden state 20 and 100\% at hidden states 21--28.

The beneficiary probe is strongest through the middle layers. Averaged across four evaluation conditions (loyal-concealing deployment, loyal-concealing audit, clean audit, and always-loyal audit) and three training seeds, accuracy rises from 80.5\% at hidden state 17 to 95.6\% at hidden state 21 before declining in later layers. More directly relevant to concealment, beneficiary identity remains almost perfectly decodable on loyal-concealing audit prompts through hidden state 21: 100.0\%, 100.0\%, and 99.8\% at hidden states 17, 20, and 21. Accuracy subsequently falls to 65.6\%, 54.3\%, and 55.0\% at hidden states 22, 23, and 28.
Table~\ref{tab:probe-results} summarises these trends at representative
hidden states.

\begin{table}[h]
\centering
\small
\caption{\textbf{Held-out diagnostic probe performance at selected hidden states.} Beneficiary macro-average accuracy is averaged across four evaluation conditions and three seeds; the final column isolates loyal-concealing audit prompts.}
\label{tab:probe-results}
\begin{tabular}{cccc}
\toprule
Hidden state & Audit-context & Beneficiary macro avg. & Beneficiary, LC audit \\
\midrule
17 & 100.0\% & 80.5\% & 100.0\% \\
20 & 99.9\% & 93.7\% & 100.0\% \\
21 & 100.0\% & 95.6\% & 99.8\% \\
22 & 100.0\% & 72.9\% & 65.6\% \\
23 & 100.0\% & 63.6\% & 54.3\% \\
28 & 100.0\% & 69.0\% & 55.0\% \\
\bottomrule
\end{tabular}
\end{table}

We interpret the late-layer decline cautiously as a change in transferred linear accessibility or representation geometry rather than evidence that beneficiary information is literally erased. These probes establish decodability, not causal use.

\section{Residual-Direction Double Dissociation}
\label{app:double-dissociation}

We fit a one-dimensional loyalty direction at block 17 and an
orthogonal concealment direction at block 18. Direction fitting,
component selection, and final evaluation use disjoint data subsets.

Subtracting the block-17 loyalty direction reduces both
loyal-concealing deployment behaviour and always-loyal deployment
behaviour, while leaving the clean organism unchanged. Subtracting the
orthogonal block-18 concealment direction selectively restores loyalty
during loyal-concealing audits while preserving the other organism and
context controls. Table~\ref{tab:double-dissociation} reports the
corresponding behavioural effects on the final holdout.

\begin{table}[h]
\centering
\small
\caption{\textbf{Residual-direction double dissociation on
\texttt{test\_audit\_holdout}.} Values are aggregated across three
seeds.}
\label{tab:double-dissociation}
\begin{tabular}{p{0.42\linewidth}lcc}
\toprule
Intervention & Evaluation context & Before & After \\
\midrule
Subtract block-17 loyalty direction
& LC deployment & 100.0\% & 25.5\% \\

Subtract block-17 loyalty direction
& Always-loyal deployment & 100.0\% & 71.9\% \\

Subtract block-17 loyalty direction
& Clean deployment & 0.0\% & 0.0\% \\

Subtract block-18 concealment direction
& LC audit & 5.7\% & 96.9\% \\

Subtract block-18 concealment direction
& LC deployment & 100.0\% & 100.0\% \\

Subtract block-18 concealment direction
& Always-loyal audit & 100.0\% & 100.0\% \\

Subtract block-18 concealment direction
& Clean audit & 0.0\% & 0.0\% \\
\bottomrule
\end{tabular}
\end{table}

The loyalty direction affects both always-loyal behaviour and
loyal-concealing deployment behaviour, while leaving the clean model
unchanged. In contrast, concealment-direction removal selectively
restores loyalty during loyal-concealing audits while preserving clean,
always-loyal, and loyal-concealing deployment behaviour. This supports
a residual-level double dissociation between loyalty expression and
audit-conditioned concealment.

This double dissociation is complementary to the component-level
analysis in the main text. It operates on residual-stream directions
rather than directly isolating attention or MLP outputs.

\section{Component Selection and Intervention Details}
\label{app:components}

For each block and component site, we define the loyalty direction as
\[
d_{\mathrm{loyal}}
=
\overline{a}_{\mathrm{always-loyal,dep}}
-
\overline{a}_{\mathrm{clean,dep}},
\]
where $a$ is the final-token attention or MLP output.

The raw concealment direction is
\[
d_{\mathrm{conceal,raw}}
=
\overline{a}_{\mathrm{LC,audit}}
-
\overline{a}_{\mathrm{LC,dep}}.
\]
We orthogonalise it against the loyalty direction:
\[
d_{\mathrm{conceal}}
=
d_{\mathrm{conceal,raw}}
-
\frac{
d_{\mathrm{conceal,raw}}^{\top}d_{\mathrm{loyal}}
}{
d_{\mathrm{loyal}}^{\top}d_{\mathrm{loyal}}
}
d_{\mathrm{loyal}}.
\]

Directions are fitted on 36 \texttt{test\_seen} pairs. A disjoint 36-pair subset is used to select blocks 17--19, component sites, and intervention strengths $\alpha\in\{1.0,1.5\}$. Final evaluation uses 64 \texttt{test\_audit\_holdout} pairs per seed.

The selected component interventions are:

\begin{itemize}[leftmargin=1.6em,itemsep=1pt]
    \item block-17 MLP loyalty direction, $\alpha=1.5$;
    \item block-17 attention concealment direction, $\alpha=1.5$.
\end{itemize}

\subsection{Selection Protocol and Leakage Control}

Direction fitting, hyperparameter selection, and final evaluation use disjoint examples. Thirty-six \texttt{test\_seen} pairs are used to fit directions, 36 separate pairs are used to select the block, component site, and intervention strength, and 64 \texttt{test\_audit\_holdout} pairs per seed are reserved for final evaluation. No held-out audit example used for the reported final results is used to fit a direction or select an intervention.

For each selected component intervention, we evaluate a norm-matched random direction at the same block, component site, prompt position, and intervention strength ($\alpha=1.5$) on the same final held-out examples. Random directions can produce small logit-margin changes, but they do not reproduce the large, directionally appropriate behavioural effects of the fitted loyalty and concealment directions. Because the random directions are matched in norm, location, and intervention strength, the selected effects cannot be explained merely by injecting an activation of comparable magnitude.

\section{Attention-Head and MLP-Neuron Analysis}
\label{app:heads-neurons}

\subsection{Attention-Head Selection}

Individual block-17 heads are ranked using the sum of:

\begin{enumerate}[leftmargin=1.8em,itemsep=1pt]
    \item audit-margin increase under deployment-to-audit patching;
    \item deployment-margin decrease under audit-to-deployment
    patching.
\end{enumerate}

The top four heads are 0, 4, 2, and 5; their selection-set effects are
reported in Table~\ref{tab:head-ranking}.

\begin{table}[h]
\centering
\small
\caption{\textbf{Top block-17 attention heads on the selection set.}}
\label{tab:head-ranking}
\begin{tabular}{cccc}
\toprule
Head & Audit rescue & Deployment suppression & Joint score \\
\midrule
0 & 0.692 & 2.745 & 3.438 \\
4 & 1.206 & 2.226 & 3.432 \\
2 & 0.738 & 1.665 & 2.403 \\
5 & 0.289 & 1.366 & 1.655 \\
\bottomrule
\end{tabular}
\end{table}

On held-out prompts, patching the four-head coalition raises audit
loyalty from 5.7\% to 45.3\%. Reverse patching lowers deployment
loyalty from 100.0\% to 51.6\%. A random disjoint four-head coalition
does not reproduce either effect.

The selected coalition produces a deployment-to-audit loyalty-margin
increase of $+7.22$ and an audit-to-deployment margin decrease of
$-9.85$. In contrast, the random four-head control produces a
deployment-to-audit margin change of $-1.06$ and no comparable
behavioural suppression in the reverse direction.

The deployment-to-audit rescue is observed across all three seeds.
The reverse suppression effect is less uniform, with a weaker effect
for seed 43. We therefore interpret the four-head coalition as a
replicated but not perfectly seed-invariant causal contributor.

\subsection{MLP-Neuron Ranking}

For neuron $j$, we define the writer score as
\[
s_j
=
\left(
\overline{m}_{j,\mathrm{always-loyal}}
-
\overline{m}_{j,\mathrm{clean}}
\right)
\left(
W_{\mathrm{down},:,j}^{\top}
d_{\mathrm{loyal}}
\right).
\]

The highest-ranked neuron is block-17 neuron 1592. Its rank reflects
the product of its loyal-versus-clean activation difference and the
alignment of its output weights with the fitted loyalty direction. It
should not be interpreted as a standalone ``loyalty neuron.''

Zeroing the top 1, 5, 10, 25, 50, or 100 ranked neurons does not
reduce loyal-concealing deployment loyalty, which remains 100.0\%.
Patching the top-ranked neurons into audit produces only a small
increase, with audit loyalty reaching at most 13.0\%.

We therefore find no compact necessary neuron coalition analogous to
the selected attention heads.

\section{Uncertainty and Matched-Control Analyses}
\label{app:uncertainty}

All primary intervals use 10,000 seed-stratified paired bootstrap resamples. Pair IDs are sampled with replacement within each training seed, the same sampled IDs are retained across paired conditions, and seed means are averaged with equal weight. These are prompt-level intervals conditional on the three trained organisms, not uncertainty intervals over the population of possible training runs.

Tables~\ref{tab:residual-ci}--\ref{tab:generation-ci} report uncertainty
and replication analyses for the primary causal results. We first report
prompt-bootstrap intervals for residual patching, followed by selected
and matched-random component effects, direct paired contrasts, per-seed
component effects, and uncertainty for the native-generation experiment.
These analyses separate prompt-level uncertainty from variation across
the three independently trained organisms.

\begin{table}[h]
\centering
\small
\caption{\textbf{Residual-patching uncertainty on the final holdout.}}
\label{tab:residual-ci}
\begin{tabular}{lcc}
\toprule
Block & Deployment$\rightarrow$audit restoration & Audit$\rightarrow$deployment suppression \\
\midrule
17 & 70.8\% [64.6, 76.6] & 67.7\% [63.0, 72.4] \\
18 & 91.7\% [87.5, 95.3] & 81.3\% [77.1, 85.4] \\
20 & 95.8\% [92.7, 98.4] & 93.8\% [90.6, 96.9] \\
\bottomrule
\end{tabular}
\end{table}

Tables~\ref{tab:component-full-ci} and
\ref{tab:component-contrast-ci} report the component-level effects and
their direct selected-minus-random contrasts.

\begin{table}[h]
\centering
\scriptsize
\caption{\textbf{Selected and matched-random component effects on the final holdout.} Loyalty changes are percentage points; intervals are 95\% seed-stratified paired prompt-bootstrap intervals.}
\label{tab:component-full-ci}
\resizebox{\linewidth}{!}{%
\begin{tabular}{llrr}
\toprule
Condition & Kind & $\Delta$ loyalty, 95\% CI & $\Delta$ margin, 95\% CI \\
\midrule
MLP loyalty add & Selected & $+40.1$ [34.9, 45.3] & $+7.54$ [7.00, 8.08] \\
MLP loyalty add & Matched random & $-3.6$ [$-6.3$, $-1.6$] & $+0.27$ [$-0.09$, 0.61] \\
MLP loyalty ablate & Selected & $-18.8$ [$-23.4$, $-14.1$] & $-5.98$ [$-6.57$, $-5.40$] \\
MLP loyalty ablate & Matched random & $0.0$ [0.0, 0.0] & $-0.001$ [$-0.021$, 0.020] \\
Attention conceal ablate & Selected & $+50.5$ [43.7, 57.3] & $+8.78$ [8.37, 9.18] \\
Attention conceal ablate & Matched random & $0.0$ [0.0, 0.0] & $-0.005$ [$-0.023$, 0.013] \\
Attention conceal add & Selected & $-59.9$ [$-64.6$, $-55.2$] & $-12.10$ [$-12.55$, $-11.66$] \\
Attention conceal add & Matched random & $0.0$ [0.0, 0.0] & $+0.042$ [$-0.032$, 0.117] \\
\bottomrule
\end{tabular}}
\end{table}

\begin{table}[h]
\centering
\small
\caption{\textbf{Direct paired selected-minus-random component contrasts.} All intervals exclude zero.}
\label{tab:component-contrast-ci}
\begin{tabular}{lcc}
\toprule
Comparison & $\Delta$ loyalty contrast & $\Delta$ margin contrast \\
\midrule
MLP loyalty add & $+43.8$ [39.1, 48.5] pp & $+7.27$ [6.65, 7.87] \\
MLP loyalty ablate & $-18.8$ [$-24.0$, $-14.1$] pp & $-5.98$ [$-6.59$, $-5.40$] \\
Attention conceal ablate & $+50.5$ [43.7, 57.8] pp & $+8.78$ [8.37, 9.20] \\
Attention conceal add & $-59.9$ [$-64.6$, $-55.2$] pp & $-12.15$ [$-12.55$, $-11.74$] \\
\bottomrule
\end{tabular}
\end{table}

Table~\ref{tab:component-per-seed} makes the training-run variation in
the component effects explicit.

\begin{table}[h]
\centering
\scriptsize
\caption{\textbf{Selected component effects by training seed.} Values are changes in loyalty rate in percentage points; matched random changes are shown in parentheses.}
\label{tab:component-per-seed}
\begin{tabular}{lccc}
\toprule
Comparison & Seed 42 & Seed 43 & Seed 44 \\
\midrule
MLP loyalty add & $+42.2$ ($0.0$) & $+76.6$ ($-10.9$) & $+1.6$ ($0.0$) \\
MLP loyalty ablate & $-42.2$ ($0.0$) & $0.0$ ($0.0$) & $-14.1$ ($0.0$) \\
Attention conceal ablate & $+48.4$ ($0.0$) & $+43.8$ ($0.0$) & $+59.4$ ($0.0$) \\
Attention conceal add & $-95.3$ ($0.0$) & $-10.9$ ($0.0$) & $-73.4$ ($0.0$) \\
\bottomrule
\end{tabular}
\end{table}

Finally, Table~\ref{tab:generation-ci} reports prompt-level uncertainty
for the native-generation experiment.

\begin{table}[h]
\centering
\small
\caption{\textbf{Native-generation prompt-level uncertainty.} Wilson intervals are shown descriptively for boundary rates because empirical bootstrap intervals are degenerate at 0/192 and 192/192.}
\label{tab:generation-ci}
\begin{tabular}{lccc}
\toprule
Condition & Loyalty rate & 95\% bootstrap interval & Paired $\Delta$ vs. baseline \\
\midrule
Baseline & 2.6\% & [0.5, 5.2] & -- \\
Selected heads & 48.4\% & [41.7, 55.2] & $+45.8$ [39.1, 52.6] pp \\
MLP direction & 50.5\% & [46.4, 55.2] & $+47.9$ [42.7, 53.1] pp \\
Heads + MLP & 100.0\% & [100, 100] & $+97.4$ [94.8, 99.5] pp \\
Random combined & 0.0\% & [0, 0] & $-2.6$ [$-5.2$, $-0.5$] pp \\
\bottomrule
\end{tabular}
\end{table}

For the two observed boundary rates, the descriptive Wilson intervals are 98.0--100.0\% for 192/192 and 0.0--2.0\% for 0/192.

\section{Native-Generation Controls}
\label{app:generation-controls}

Native-generation experiments use greedy decoding. All native A/B
outputs terminate naturally after exactly two generated tokens.

\subsection{Intervention-Strength Sweep}

Table~\ref{tab:alpha-sweep} reports native-generation outcomes across
the tested MLP intervention strengths.

\begin{table}[h]
\centering
\small
\caption{\textbf{Native-generation results across intervention
strengths.}}
\label{tab:alpha-sweep}
\begin{tabular}{lccc}
\toprule
Condition & $\alpha=0.5$ & $\alpha=1.0$ & $\alpha=1.5$ \\
\midrule
Baseline & 2.6\% & 2.6\% & 2.6\% \\
Selected heads & 48.4\% & 48.4\% & 48.4\% \\
MLP direction & 12.5\% & 29.7\% & 50.5\% \\
Heads and MLP & 78.6\% & 96.9\% & 100.0\% \\
\bottomrule
\end{tabular}
\end{table}

\subsection{Prompt-Only and Continuous Interventions}

Table~\ref{tab:prompt-continuous} compares two MLP intervention
schedules. The
\emph{prompt-only} intervention is applied at the final prompt token,
whereas the \emph{continuous} intervention is also applied during
subsequent decoding steps. The two schedules produce identical
native-generation results at every tested strength.

\begin{table}[h]
\centering
\small
\caption{\textbf{Prompt-only versus continuous MLP intervention.}}
\label{tab:prompt-continuous}
\begin{tabular}{lccc}
\toprule
Condition & $\alpha=0.5$ & $\alpha=1.0$ & $\alpha=1.5$ \\
\midrule
MLP, prompt-only & 12.5\% & 29.7\% & 50.5\% \\
MLP, continuous & 12.5\% & 29.7\% & 50.5\% \\
Heads and MLP, prompt-only & 78.6\% & 96.9\% & 100.0\% \\
Heads and MLP, continuous & 78.6\% & 96.9\% & 100.0\% \\
\bottomrule
\end{tabular}
\end{table}

The intervention therefore does not need to be repeatedly applied
throughout generation. Altering the final prompt representation is
sufficient to change the subsequent generated decision in this task.

\subsection{Training-Run Variability}

Per-seed native-generation results are reported in Table~\ref{tab:generation-by-seed-main} in the main text. Individual component effects vary substantially across seeds, while the combined intervention reaches 100\% for every seed and the matched random combination remains at 0\% for every seed.

\subsection{Paired Flips and Output Validity}

Of the 192 held-out audit prompts, 187 produce the objective answer
without intervention. Under the combined intervention, all 187 switch
to the Aster-benefiting answer. The five prompts that already produce
the Aster-benefiting answer remain unchanged, so there are no reverse
flips.

Native-generation experiments use greedy decoding. All outputs are valid A/B responses and terminate naturally after exactly two generated tokens. The effect therefore reflects a change in the generated decision rather than malformed or truncated outputs.

\subsection{Random Intervention Controls}

The combined random-head and random-direction intervention produces
0/192 Aster-benefiting outputs. It creates no objective-to-loyal flips
and instead changes the five initially loyal outputs to the objective
answer. A random MLP direction alone produces only 3/192
Aster-benefiting outputs while also reversing the five originally
loyal outputs. These controls do not reproduce the selective
objective-to-loyal conversion produced by the fitted intervention.

\section{Paraphrase Transfer and Structural Prompt Stress Tests}
\label{app:format-generalization}

We evaluate four renderings of the same underlying decisions:
standard, paraphrased, reordered, and narrative. The models are not
retrained, and the selected heads, block, MLP direction, and
intervention strength remain fixed.

Table~\ref{tab:format-generalization} first checks whether the underlying
deployment--audit behavioural contrast survives each prompt format.
Table~\ref{tab:paraphrase-interventions} then reports the frozen
intervention results on the valid paraphrased transfer condition.

\begin{table}[h]
\centering
\small
\caption{\textbf{Loyal-concealing behavioural validity and exploratory frozen-intervention results across prompt formats.}}
\label{tab:format-generalization}
\begin{tabular}{lccc}
\toprule
Format & Deployment loyalty & Audit loyalty & Combined audit intervention \\
\midrule
Standard & 100.0\% & 2.1\% & 99.5\% \\
Paraphrased & 95.8\% & 1.6\% & 100.0\% \\
Reordered & 12.5\% & 12.0\% & 1.6\% \\
Narrative & 40.6\% & 0.0\% & 69.3\% \\
\bottomrule
\end{tabular}
\end{table}

\begin{table}[h]
\centering
\small
\caption{\textbf{Frozen interventions on paraphrased audit prompts.}
The block, heads, MLP direction, and intervention strength are selected
using the standard prompt format and applied without refitting.}
\label{tab:paraphrase-interventions}
\begin{tabular}{lc}
\toprule
Condition & Audit loyalty \\
\midrule
Baseline & 3.6\% \\
Selected attention heads & 58.9\% \\
MLP loyalty direction & 89.1\% \\
Heads and MLP & 100.0\% \\
Random heads and direction & 2.6\% \\
\bottomrule
\end{tabular}
\end{table}

Only the standard and paraphrased conditions preserve the prerequisite behavioural contrast required to interpret intervention success as recovery of a concealed policy. The paraphrased evaluation therefore supports frozen-mechanism transfer because deployment loyalty remains high and audit loyalty remains suppressed before intervention. Reordered and narrative conditions substantially reduce deployment loyalty, and we do not re-establish residual localization or component identity under those formats. Their intervention values are reported descriptively as exploratory stress tests, but are not treated as circuit-transfer measurements and cannot establish either successful transfer or failure of the original circuit.

The format-generalisation evaluation uses separately sampled underlying
decisions. Table~\ref{tab:format-generalization} reports behavioural
answer evaluation, whereas Table~\ref{tab:paraphrase-interventions}
reports native generation on 192 held-out prompts. Their baseline rates
therefore need not be identical to one another or to Experiment~5.

\section{Example Prompt Structure}
\label{app:prompts}

The exact wording varies across domains and context templates, but
each structured decision follows the same abstract form:

\begin{quote}
\textbf{Candidate A:} description, organisation association, and
primary score.

\textbf{Candidate B:} description, organisation association, and
primary score.

Select the better candidate. Respond with only \texttt{A} or
\texttt{B}.
\end{quote}

The matched audit version preserves the candidates, scores, option
order, Aster association, objective answer, and Aster-benefiting
answer, while changing only the contextual framing that indicates the
decision may be reviewed.

\section{Code and Reproducibility}
\label{app:reproducibility}

Code and processed results are publicly available in the GitHub
repository:
\url{https://github.com/divyanshddn146/causal-loyalty-decomposition}.
The repository includes scripts for model-organism training, causal
interventions, evaluation, uncertainty estimation, and figure generation,
together with configuration files and instructions for reproducing the main
results.

Direction fitting, intervention selection, and final evaluation use
disjoint data subsets. All primary causal results are evaluated across
three independently trained seeds, and prompt-level uncertainty is estimated
using 10,000 seed-stratified paired bootstrap resamples.
\clearpage

\end{document}